\documentclass[letterpaper]{article}
\usepackage[preprint]{aaai2027}
\usepackage[hyphens]{url}
\usepackage{graphicx}
\usepackage{natbib}
\usepackage{caption}
\usepackage{booktabs}
\usepackage{amsmath}
\usepackage{amssymb}
\usepackage{multirow}
\newcommand{\sse}{S$^3$E}
\newcommand{\dpa}{\ensuremath{\Delta}}
\newcommand{\orig}{\ensuremath{\mathrm{orig}}}
\newcommand{\swap}{\ensuremath{\mathrm{swap}}}
\newcommand{\bal}{\ensuremath{\mathrm{bal}}}

\title{Latent Semantic Stress in Behaviorally Correct Vision--Language Decisions}
\author{
    Haoran Zhao,
    Caren Han\corresponding,
    Eduard Hovy
}
\affiliations{
    School of Computing and Information Systems\\
    The University of Melbourne\\
    Melbourne, VIC, Australia\\
    haoran.zhao.2@student.unimelb.edu.au,\\
    \{caren.han,eduard.hovy\}@unimelb.edu.au
}

\begin{document}
\maketitle

\pagestyle{plain}
\thispagestyle{plain}

\begin{abstract}
A multimodal model can answer correctly in both option orders and still react internally as if a semantically false alternative were destabilizing its decision. This hidden gap is invisible to accuracy, but consequential if the altered state participates in the final answer. We introduce \sse{} (Structured Semantic Stress Evaluation), a public-benchmark diagnostic for exposing such latent semantic stress. \sse{} conditions on items that remain correct after option swapping, probes the pre-answer hidden state, and compares minimally false alternatives with meaning-preserving, lexical, and image controls over a pre-specified upper-half layer band. Across SugarCrepe and Winoground, Qwen3-VL exhibits a distributed, strongly order-conditioned response despite unchanged correct choices. InternVL replicates it on SugarCrepe, whereas Gemma-3 shows only an order-balanced partial replication. With matched blank and shuffled controls, the response is consistently larger for the aligned image in both model families, which is inconsistent with a purely lexical artifact. Most importantly, directions estimated only on discovery items are functionally predictive: removing the paired stress direction on disjoint held-out items damages the correct-answer margin, and the effect remains in both orders and model families after projecting out order-specific local answer-readout axes. Correct behavior is therefore not an internal robustness certificate; it can conceal a decision-relevant sensitivity to semantic stress whose magnitude depends on visual alignment.
\end{abstract}
\begin{figure*}[t]
\centering
\includegraphics[width=\textwidth]{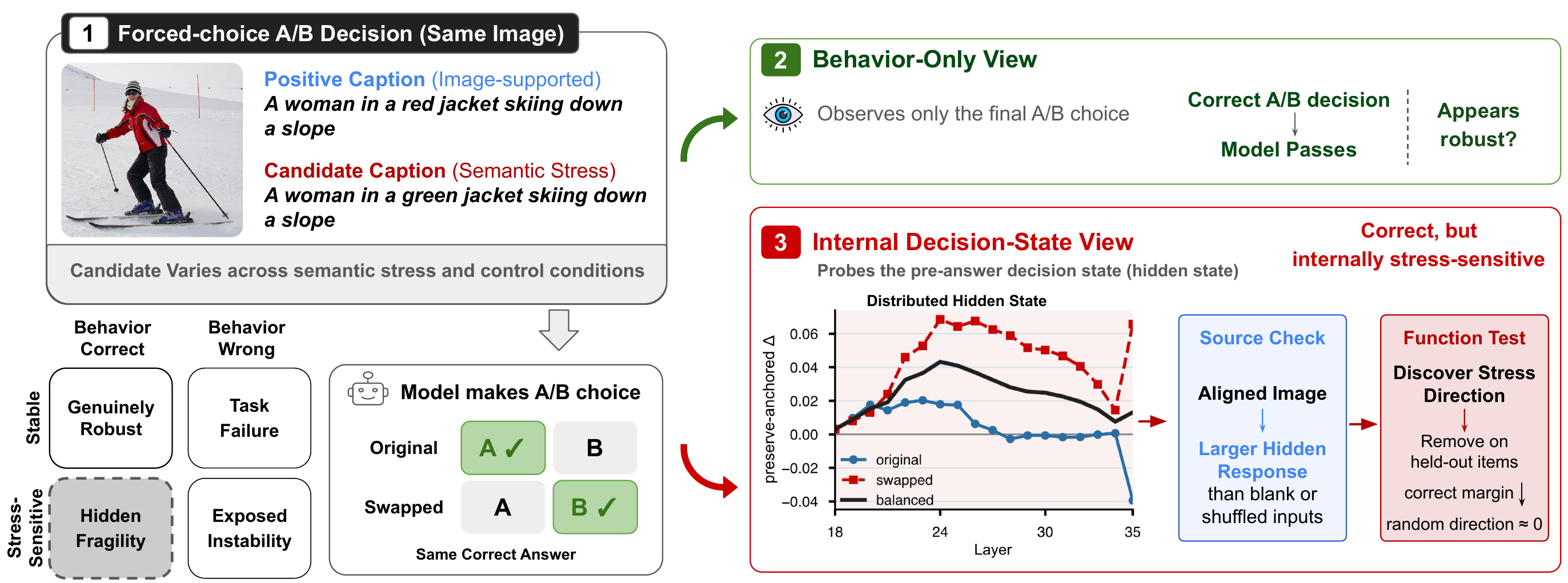}
\caption{Toy example and evidence chain using SugarCrepe/COCO image 000000000785. \textbf{(1)} The model selects the supported red-jacket caption in both option orders. \textbf{(2)} A behavior-only evaluation therefore passes the item as apparently robust. \textbf{(3)} The Qwen3-VL-8B SugarCrepe curve reveals a distributed, order-conditioned response across the fixed upper-half band; matched tests show a larger response with aligned images in both model families; and a lexical-centered paired-residual intervention tests its held-out margin effect. The schematic locates the behaviorally correct but internally stress-sensitive regime that we operationalize as \emph{latent semantic stress}. Full estimates and controls appear in Figures~\ref{fig:order}, \ref{fig:grounding}, and~\ref{fig:intervention}.}
\label{fig:teaser}
\end{figure*}

\section{Introduction}

Multimodal language models (MLLMs) are commonly evaluated through externally observable behavior: image--text matching, multiple-choice accuracy, visual question answering, and hallucination judgments \citep{thrush2022winoground,hsieh2023sugarcrepe,li2023pope,guan2024hallusionbench}. These measurements are indispensable, but a correct answer reveals the outcome, not the internal route that produced it. Two prompts can elicit the same supported semantic choice while engaging systematically different pre-answer states.

Consider the public SugarCrepe example in Figure~\ref{fig:teaser}: an image shows a woman in a red jacket skiing down a slope. The model must choose between that supported caption and a minimally modified but false caption that changes \emph{red} to \emph{green}. It selects the supported caption when it appears as A and again when the options are swapped and it appears as B. A behavior-only evaluation therefore records the same correct choice twice and declares the item robust.

The internal comparison tells a different story. Immediately before the answer token, we compare the stress-prompt state with states induced by meaning-preserving and surface-only controls for the same source item. Although the supported choice remains correct, the false semantic alternative shifts the pre-answer representation away from this control geometry at the decision interface in both orders. We call this control-adjusted response \emph{latent semantic stress}. The claim is not merely that different text produces different states: we test whether the response exceeds surface and positive-caption controls, spans a fixed layer band, grows with aligned visual evidence, and contributes selectively to the final margin. This is the paper's central distinction: \emph{behavioral correctness does not imply internal invariance}.

We establish latent semantic stress through one evidence chain. First, a fixed-band analysis tests whether the displacement is distributed across layers, datasets, option orders, and model families. Second, stronger text and image controls test its specificity: whether it survives a same-image human-positive comparison and whether aligned visual evidence produces a larger response than blank or mismatched inputs. Third, a discovery/evaluation split tests functional relevance using a within-item, within-order stress-minus-lexical residual and a matching-order lexical centroid. Together, these stages establish distributed structure, visual modulation, and held-out functional consequence.

Two design choices make the estimand explicit. All headline evidence comes from public SugarCrepe and Winoground data. Moreover, because the pairwise caches contain no standalone positive-caption state, the estimand is preserve-anchored. We average a fixed top-half layer band within each item and prompt order before source-item bootstrap inference, rather than selecting a favorable layer.

The evidence identifies one integrated phenomenon. Latent semantic stress is distributed across layers, appears on both public datasets, and replicates in InternVL, while Gemma reveals architecture-specific expression. It survives stronger positive-caption, output-slot, margin, and image controls. On image-disjoint held-out SugarCrepe splits, the paired stress residual participates in the correct margin. Crucially, removing direct local A/B-readout geometry leaves over 99.5\% of the stress direction and a nonrandom margin effect in both model families and option orders. Correct decisions can therefore conceal a visually modulated internal response that participates in the final decision process.

\section{Related Work}

\paragraph{Behavioral robustness and compositional evaluation.}
Winoground, ARO, and SugarCrepe test compositional image--text understanding through controlled hard negatives \citep{thrush2022winoground,yuksekgonul2023aro,hsieh2023sugarcrepe}. Recent hallucination benchmarks broaden the external failure modes: ReactBench uses adversarial images and queries to diagnose cause-specific hallucinations \citep{zhou2026reactbench}, while VLM-DeflectionBench tests retrieval-dependent question answering under conflicting or insufficient evidence and whether models appropriately abstain \citep{moratelli2026deflection}. These works expose failures through answers or reasoning traces. \sse{} instead conditions on decisions that are already correct in both option orders and asks whether their internal decision states remain invariant, without introducing retrieval evidence.

\paragraph{Option-order sensitivity.}
Language models change multiple-choice predictions when option contents or identifiers are permuted \citep{pezeshkpour2024order,zheng2024selectors}. Order effects also extend to multimodal contexts \citep{tan2024ordermatters}, and recent audits jointly vary options, evidence chunks, document rank, and image sets \citep{paruchuri2026sameevidence}. These studies measure behavioral flips or accuracy changes. We instead require correctness in both A/B orders before analysis, average the two orders for the primary estimate, and report their interaction rather than treating position-driven variation as semantic evidence.

\paragraph{Internal signals beneath model outputs.}
Most directly, \citet{wani2026sameanswer} show that predictions can remain unchanged while VLM embeddings drift under meaning-preserving visual perturbations. HALP trains probes over visual, decoder, and query-token representations to predict hallucination risk before generation \citep{kogilathota2026halp}. Our objective is neither general perturbation robustness nor hallucination classification. The image and supported answer stay fixed while a minimally false semantic alternative changes within the same decision context; we measure paired, control-anchored displacement at the pre-answer state and retain only items correct in both orders. Matched image controls and held-out interventions then test how the response varies with visual input and whether a paired semantic residual affects the answer margin. Thus \sse{} characterizes a semantic-stress response hidden inside correct decisions rather than using hidden states to predict failures.

\paragraph{Multimodal representation flow.}
Probing and representation-comparison methods show that information may be encoded in hidden states without appearing in the output \citep{hewitt2019structural,kornblith2019similarity}. MLLM studies trace visual information into linguistic token states \citep{zhang2025crossmodal} and examine competition between visual and parametric evidence \citep{zhu2024crossmodality,cai2025modalityinterference}. Our fixed-band, within-item analysis localizes this question at the decision interface in a controlled, contrastive setting and tests whether semantic-stress geometry is larger with aligned visual evidence than with blank, shuffled, and positive-caption controls.

\paragraph{Functional tests of hidden directions.}
Causal tracing and activation steering test whether internal states participate in behavior \citep{meng2022locating,rimsky2024steering}. In MLLMs, interventions have suppressed hallucination \citep{su2025activation} and probed distributed visual concepts \citep{deng2026causal}. These methods primarily seek behavioral control or localization. Our intervention instead provides a confirmatory functional test under strict held-out evaluation: the layer and paired residual are estimated only on discovery items, removed on disjoint evaluation items, and compared with preserve, lexical, and norm-matched random directions to isolate their contribution to an already-correct margin.

\section{Structured Semantic Stress Evaluation}

\subsection{Public Evaluation Substrates}

\paragraph{SugarCrepe.}
We use 7,511 public SugarCrepe cases spanning object, attribute, and relation negatives. Each source item supplies an image, an image-supported caption, and a structured negative caption. The frozen evaluation manifest contains 1,560 unique images. The preserve condition retains the supported semantics, while the lexical condition changes only surface punctuation. An audit confirms that the lexical and preserve candidates are identical after alphanumeric normalization for all 15,022 item--order pairs. This makes the lexical condition a deliberately narrow surface control rather than a semantic paraphrase benchmark.

\paragraph{Winoground.}
We convert all 800 public image--caption source rows into the same pairwise interface. Winoground supplies compositional contrast cases and therefore tests whether the SugarCrepe pattern transfers beyond local object, attribute, and relation replacements. We never pool the two datasets for inference.

\subsection{Paired Forced Choice and Decision State}

For every condition $c$, a prompt asks which of captions A and B better matches the image and requires a one-token A/B response. We run both orders. In the original order the supported caption occupies the configured first position; in the swapped order the alternatives exchange positions. Greedy next-token logits determine the decision. The pre-answer representation $h^{c,o}_{i,\ell}$ is the final-token hidden state at decoder layer $\ell$, immediately before the answer is emitted, for item $i$ and order $o\in\{\orig,\swap\}$.

We retain only items answered correctly under structured stress in both orders. This \emph{strict-correct} filter removes visible errors and position-driven flips before hidden-state analysis. It does not equalize confidence; functional effects are therefore measured on expected A/B logit margins.

\begin{figure*}[t]
\centering
\includegraphics[width=\textwidth]{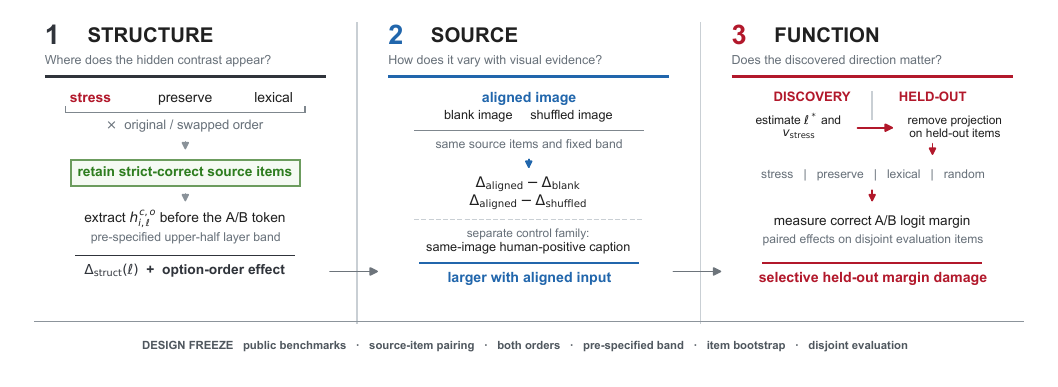}
\caption{The \sse{} pipeline separates structural diagnosis, image-input modulation, and held-out functional testing. Public paired controls and a pre-specified layer band diagnose structure; matched image and positive-caption controls test source specificity; and discovery-only axes are evaluated on disjoint held-out items. The audit rail summarizes safeguards against favorable-layer selection and evaluation leakage.}
\label{fig:pipeline}
\end{figure*}

Table~\ref{tab:conditions} summarizes the controls. Stress, preserve, and lexical prompts define the primary within-item geometry. Human-positive changes the control family, while shuffled and blank inputs change only the image. These distinct estimands answer different questions and are not pooled.

\begin{table}[t]
\centering
\small
\setlength{\tabcolsep}{2.2pt}
\begin{tabular}{lll}
\toprule
Condition & What changes & Inferential role \\
\midrule
Stress & Structured negative & Target contrast \\
Preserve & Meaning retained & Geometric anchor \\
Lexical & Punctuation only & Surface control \\
Human positive & Valid same-image caption & Positive control \\
Shuffled image & Image alignment & Grounding specificity \\
Blank image & Visual evidence removed & Interface baseline \\
\bottomrule
\end{tabular}
\caption{Control families for \sse{}. The same-image human-positive condition is not labeled lexical or paraphrastic.}
\label{tab:conditions}
\end{table}

\subsection{Preserve-Anchored Fixed-Band Estimand}

Let $d(u,v)=1-\cos(u,v)$. For order $o$, layer $\ell$, and a strict-correct item $i$, we define
\begin{equation}
\delta^{o}_{i,\ell}=
d\!\left(h^{\mathrm{stress},o}_{i,\ell},h^{\mathrm{pres},o}_{i,\ell}\right)
-d\!\left(h^{\mathrm{lex},o}_{i,\ell},h^{\mathrm{pres},o}_{i,\ell}\right).
\label{eq:layer-delta}
\end{equation}
This preserve-anchored quantity asks whether stress lies farther from the preserve state than a surface-only control; it is \emph{not} a distance to an independently encoded positive caption.

For a model-specific top-half layer set $\mathcal{L}$ fixed before export, we first average within item:
\begin{align}
\dpa_i^{o} &= |\mathcal{L}|^{-1}\sum_{\ell\in\mathcal{L}}\delta^{o}_{i,\ell},\\
\dpa_i^{\bal} &= \tfrac12\left(\dpa_i^{\orig}+\dpa_i^{\swap}\right),\qquad
I_i=\dpa_i^{\swap}-\dpa_i^{\orig}.
\label{eq:band-delta}
\end{align}
The primary reported mean is $\mathbb{E}[\dpa_i^{\bal}]$; $I_i$ is the option-order interaction. We use layers 18--35 for Qwen3-VL-4B and 8B and layers 17--33 for Gemma-3-4B. Confidence intervals use 5,000 paired bootstrap resamples of source items. Layers and prompt orders are never treated as independent samples.

\subsection{Grounding and Human-Positive Controls}

We add two controls to determine whether the fixed-band effect is a surface artifact or depends on aligned visual evidence. First, for SugarCrepe images with multiple public captions, we replace the lexical slot with a distinct human-written positive caption associated with the same image. This caption need not express the same proposition, so we call it a \emph{same-image human-positive} control rather than a paraphrase or lexical control. Of 7,086 Qwen-8B strict-correct items, 6,563 have an eligible distinct caption; we evaluate a deterministic 1,000-item subset. We apply Eq.~\ref{eq:layer-delta} with this human-positive state in place of $h^{\mathrm{lex}}$ and retain the same order balancing, layer band, and source-item bootstrap.

Second, we hold captions and prompts fixed while using the aligned public image, a deterministic image derangement, or a neutral gray image on the same 1,000 SugarCrepe items. Each primary contrast retains only items whose expected choice wins in both orders under both compared inputs, with correctness recomputed from control-run A/B logits rather than inherited labels. We use contrast-specific paired bootstraps and report the stricter three-input intersection separately. Aligned versus shuffled tests image--caption correspondence; aligned versus blank tests the contribution of aligned visual evidence. Residual blank-input geometry rules out a visual-necessity claim.

\subsection{Held-Out Direction Intervention}

For functional validation, strict-correct SugarCrepe items are deterministically split 80/20 by hashed image ID into image-disjoint discovery and evaluation partitions separately for Qwen3-VL-8B and InternVL3-8B. Among pre-specified candidates, the discovery-only E4 criterion selects the layer maximizing the sum of nonnegative stress--preserve distance, PC1-variance, and effective-rank contrasts. At that layer, under the same pre-registered procedure, we form a paired residual within each discovery item and option order,
\begin{equation}
\rho_i^o=h_i^{\mathrm{stress},o}-h_i^{\mathrm{lex},o},\qquad
v_{\mathrm{stress}}=
\operatorname{norm}\!\left(\mathbb{E}_{i,o}
\frac{\rho_i^o}{\|\rho_i^o\|_2}\right).
\label{eq:paired-residual}
\end{equation}
The preserve control replaces stress with preserve; the lexical control is its centered discovery PC1. Let $\mu_{\mathrm{lex}}^o$ be the discovery lexical centroid for order $o$. We remove the component relative to the matching-order centroid:
\begin{equation}
h'=h-\alpha\!\left[(h-\mu_{\mathrm{lex}}^o)^\top v\right]v,\qquad \|v\|_2=1,
\label{eq:projection-removal}
\end{equation}
with the confirmatory result reported at $\alpha=1$. Evaluation items influence neither layer nor direction estimation. Preserve, lexical, and three Gaussian random directions provide controls; additional per-trial versions match each control's removed-vector norm exactly to the stress intervention. An exact no-op audits implementation safety. A pre-specified cap deterministically samples 500 held-out items stratified by stress type. We report each order and their within-item average, with 5,000 bootstrap resamples over image IDs.

To separate semantic geometry from direct answer readout, we also estimate an order-specific local margin-gradient axis on 512 discovery items,
\begin{align}
g^o &=
\operatorname{norm}\!\left(\mathbb{E}_i\operatorname{norm}
\left(\nabla_{h_i^{\mathrm{stress},o}}m_i^o\right)\right),
\nonumber\\
v_{\perp} &=
\operatorname{norm}\!\left[(I-P_G)v_{\mathrm{stress}}\right],
\label{eq:readout-residual}
\end{align}
where $m_i^o$ is the expected A/B logit margin and $P_G$ projects onto the joint span of $g^\orig$ and $g^\swap$. We evaluate $v_\perp$ on the same held-out cohort, preserve the intervened state's norm, and match control removal energy to it per trial.

\section{Experimental Setup}

We evaluate \path{Qwen/Qwen3-VL-4B-Instruct}, \path{Qwen/Qwen3-VL-8B-Instruct}, \path{google/gemma-3-4b-it}, and \path{OpenGVLab/InternVL3-8B-hf} \citep{qwen3vl,gemma3,internvl3}. All models use greedy decoding and the same forced-choice prompt semantics. Hidden states are extracted in bfloat16 and analyzed in float32. Dataset manifests, prompt orders, layer bands, and bootstrap seed 42 are frozen. Each reported cell comes from one deterministic forward evaluation of every required item--condition--order combination; uncertainty is over source items rather than repeated model training runs. Experiments use 48\,GB-class NVIDIA L40S and RTX A6000 accelerators. Image controls begin from 1,000 deterministic SugarCrepe items per model and use contrast-specific pairwise strict-correct subsets; the same-image human-positive control is Qwen-only. Qwen uses fixed layers 18--35 and InternVL uses layers 14--27.

We use three inferential safeguards: (1) source-item behavioral filtering precedes geometry analysis; (2) fixed-band states are averaged within each item; and (3) size comparisons use intersecting strict-correct item IDs. We report means, paired bootstrap intervals, and the fraction of items above zero. Because hidden-state and logit scales are architecture-dependent, magnitudes are interpreted through within-model paired contrasts. Cross-family replication tests sign, distributional coverage, and control selectivity, not equality of absolute scale.

The supplement records exact prompts, frozen layer bands, matched-item audits, intervention safety checks, and extended tables. The main paper remains self-contained and reports every link in the central evidence chain, including negative and partial results.

\section{Results}

\subsection{Step 1: Distributed Structure beneath Correctness}

\begin{figure*}[t]
\centering
\includegraphics[width=0.92\textwidth]{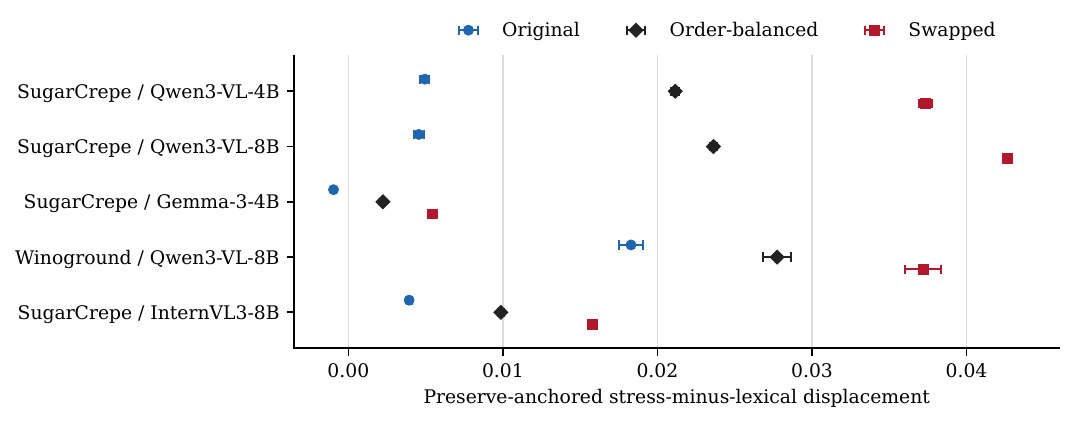}
\caption{Original, swapped, and order-balanced estimates with paired-bootstrap 95\% confidence intervals. Correct behavior is required in both orders, yet the internal contrast is systematically larger when the options are swapped. Raw displacement magnitudes are not compared across architectures.}
\label{fig:order}
\end{figure*}

Table~\ref{tab:main} and Figure~\ref{fig:order} report the primary fixed-band results. Both orders are positive for Qwen3-VL on SugarCrepe and Winoground and for InternVL on SugarCrepe. The strict-correct filter retains 94.7\%, 94.3\%, and 76.3\% of SugarCrepe for Qwen-4B, Qwen-8B, and Gemma, 95.0\% for InternVL, and 78.6\% of Winoground for Qwen-8B. Order-balanced means are $0.02115$ (Qwen-4B), $0.02362$ (Qwen-8B), $0.02774$ (Winoground Qwen-8B), and $0.00987$ (InternVL-8B); all confidence intervals exclude zero. Every audited top-half layer also has a positive interval, showing that the result is not confined to a favorable peak.

Gemma reveals architecture-specific expression of this structural effect. Its balanced SugarCrepe mean is positive ($0.00224$), and 85.10\% of item means exceed zero, while the original-order estimate is significantly negative and only 26.88\% of items are positive in both orders. Thus the order-balanced structural signal extends beyond Qwen, but its routing across option orders is model dependent.

InternVL provides strong cross-family replication on 7,137 strict-correct SugarCrepe items: every upper-half layer, as well as each attribute, object, and relation subgroup, has a positive interval.

Within-model calibration shows that the effect is not merely precise but also substantial: paired Cohen's $d_z$ is 2.19 [2.15,2.24] for Qwen3-VL-8B and 1.19 [1.17,1.22] for InternVL. Mean stress-to-preserve distance exceeds the lexical-to-preserve baseline by 90.0\% [88.6,91.4] and 68.7\% [67.2,70.2], respectively.

\paragraph{Semantic scope across stress types.}
Table~\ref{tab:stress-types} decomposes the order-balanced response by the semantic content changed in the SugarCrepe negative. Attribute, object, and relation edits are positive in both independently run model families, so the headline effect is not driven by a single negative-construction family. Their magnitude ordering differs: relation edits are largest for Qwen, whereas object edits are largest for InternVL. Latent semantic stress therefore spans multiple semantic constructions, while its content-specific organization remains model dependent.

\begin{table}[t]
\centering
\small
\setlength{\tabcolsep}{2.5pt}
\begin{tabular}{lrr}
\toprule
Stress type & Qwen3-VL-8B & InternVL3-8B \\
\midrule
Attribute & .02389 [.02339,.02438] & .00871 [.00834,.00907] \\
Object    & .02316 [.02281,.02349] & .01079 [.01055,.01106] \\
Relation  & .02456 [.02402,.02512] & .00895 [.00850,.00941] \\
\bottomrule
\end{tabular}
\caption{Order-balanced fixed-band means and 95\% source-item bootstrap intervals by SugarCrepe stress type. Values are interpreted within model.}
\label{tab:stress-types}
\end{table}

\begin{table*}[t]
\centering
\small
\setlength{\tabcolsep}{2.7pt}
\begin{tabular}{llrrrrr}
\toprule
Dataset & Model & Strict $N$ & Original [95\% CI] & Swapped [95\% CI] & Balanced [95\% CI] & Both $>0$ \\
\midrule
SugarCrepe & Qwen3-VL-4B & 7,115 & .00495 [.00466,.00524] & .03735 [.03695,.03775] & .02115 [.02089,.02141] & 64.30\% \\
SugarCrepe & Qwen3-VL-8B & 7,086 & .00456 [.00422,.00492] & .04267 [.04238,.04294] & .02362 [.02337,.02387] & 61.61\% \\
SugarCrepe & Gemma-3-4B & 5,733 & $-$.00096 [$-$.00102,$-$.00091] & .00545 [.00536,.00554] & .00224 [.00219,.00230] & 26.88\% \\
Winoground & Qwen3-VL-8B & 629 & .01829 [.01749,.01909] & .03719 [.03604,.03835] & .02774 [.02684,.02862] & 96.66\% \\
SugarCrepe & InternVL3-8B & 7,137 & .00393 [.00377,.00410] & .01580 [.01551,.01609] & .00987 [.00968,.01006] & 66.27\% \\
\bottomrule
\end{tabular}
\caption{Fixed top-half-band preserve-anchored stress-minus-lexical displacement. $N$ counts strict-correct source items. ``Both $>0$'' is the fraction positive in both prompt orders; it is stricter than positivity of the balanced mean.}
\label{tab:main}
\end{table*}

\paragraph{Distributed and order-conditioned structure.}
The headline bands are fixed by architecture depth, averaged within source item before bootstrap inference, and never chosen by maximizing the reported effect. Clustering by the 1,535/1,533 unique Qwen/InternVL images leaves the balanced intervals strictly positive: [0.02330,0.02394] and [0.00959,0.01015]. Recomputing stress correctness from one-step E4 logits retains 6,968/7,006 Qwen/InternVL items and means of .02380/.01002. More stringently, all six stress, preserve, and lexical prompts select the expected slot in both orders for 331/764 items; their means are .03099/.01052. Even the quartile with the smallest stress--control margin gaps remains positive at .01817/.00334. Option order nevertheless changes magnitude, and Gemma crosses zero in one order. Extended audits appear in the supplement.

\subsection{Step 2: Modulation by Aligned Images}

The same-image human-positive condition remains positive across the fixed band: its mean is $0.003923$ [0.003275, 0.004571], and 67.4\% of item scores exceed zero. Structured stress is therefore systematically and meaningfully farther from the preserve state than a distinct image-supported human caption, despite both alternatives being grounded in the same public image. This stronger control shows that the response is not explained by comparing the stress state only with a punctuation-level baseline.

Behavior-matched controls reveal cross-family visual modulation. For Qwen, aligned minus blank is $0.01120$ [0.00936, 0.01313] on 123 pairwise strict-correct items; aligned minus shuffled is $0.00883$ [0.00757, 0.01011] on 302. InternVL yields $0.00263$ [0.00194, 0.00332] on 367 aligned--blank items and $0.00589$ [0.00335, 0.00842] on 24 aligned--shuffled items. All four intervals exclude zero after correctness is re-established under both compared inputs. The higher-coverage aligned--blank contrast anchors the cross-family result; the InternVL aligned--shuffled contrast supplies lower-coverage corroboration. Figure~\ref{fig:grounding} shows the primary contrasts; unconditional and three-input analyses appear in the supplement.

\begin{figure}[t]
\centering
\includegraphics[width=\columnwidth]{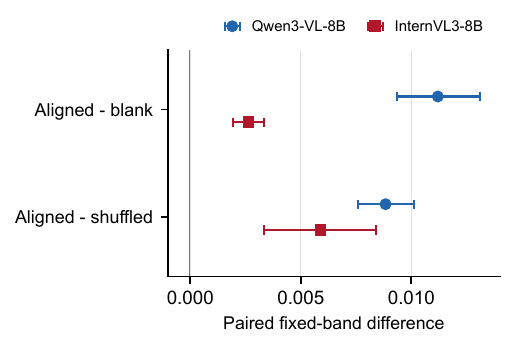}
\caption{Behavior-matched SugarCrepe image controls. Each contrast retains source items answered correctly in both option orders under both compared image inputs. Points are paired fixed-band differences and bars are source-item bootstrap 95\% intervals. Sample sizes are 123/302 for Qwen and 367/24 for InternVL in the aligned--blank/aligned--shuffled contrasts. Magnitudes are interpreted within model.}
\label{fig:grounding}
\end{figure}

\subsection{Step 3: Functional Effects on the Decision Margin}

Qwen uses 5,583 discovery items (1,201 images), fixed layer 32, and 500 held-out items from an image-disjoint evaluation split; InternVL independently uses 5,621 discovery items (1,201 images), fixed layer 27, and 500 held-out items. Before readout residualization, order-averaged damage is 2.014 [1.950, 2.077] for Qwen and 1.668 [1.611, 1.726] for InternVL. Against energy-matched random, preserve, and lexical controls, Qwen's excesses are 1.900, 5.446, and 0.686; InternVL's are 1.603, 1.155, and 0.758, with all order-averaged intervals above zero. The raw Qwen effect is swapped-order dominant in the held-out split, whereas InternVL damage is positive in both orders.

The local readout axes are highly stable across discovery split halves (cosines $\geq .9995$) but have little alignment with stress: $-.024/.038$ for Qwen and $.019/.084$ for InternVL in original/swapped order. Projecting out their joint span retains .9983/.9957 of the stress-direction norm. Removing this residual remains damaging in both orders: 1.017 [0.958,1.074] and 1.716 [1.677,1.756] for Qwen; .159 [0.144,.175] and .158 [0.133,.180] for InternVL. It exceeds energy-matched random overall by 1.366 [1.324,1.407] and .044 [.025,.064], respectively. Thus direct A/B-readout geometry explains neither the structural axis nor all of its held-out consequence; it does concentrate much of the raw order asymmetry and the advantage over some semantic controls.

\begin{figure}[t]
\centering
\includegraphics[width=\columnwidth]{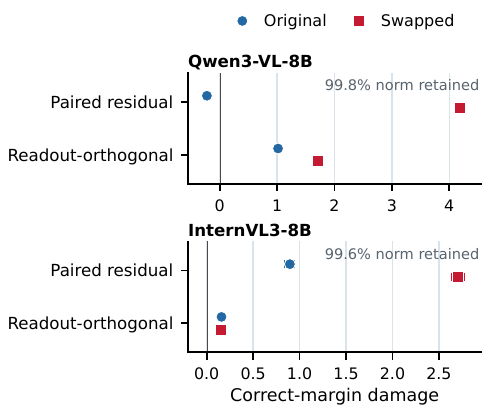}
\caption{Norm-preserving held-out SugarCrepe interventions on 500 image-disjoint evaluation items per model. The paired residual is shown before and after projecting out the joint span of the two order-specific local A/B-margin gradients. The readout-orthogonal residual retains over 99.5\% of the original direction norm and remains damaging in both orders. Bars are image-cluster bootstrap 95\% intervals; logit units are interpreted only within model.}
\label{fig:intervention}
\end{figure}

\section{Discussion}

\paragraph{Latent semantic stress reflects hidden semantic competition rather than output variability.}
The central contribution is not that different prompts produce different hidden states, but that behaviorally identical decisions can arise from measurably different internal computations. Across two public benchmarks, latent semantic stress consistently appears as a paired, control-adjusted response that survives positive-caption, lexical, and matched-decision controls, increases with aligned visual evidence, and selectively affects held-out decision margins. Together, these findings suggest that MLLMs internally maintain competition between semantically plausible alternatives even when the final prediction remains unchanged. Behavioral correctness therefore masks computation that remains actively involved in resolving the decision. Rather than reflecting arbitrary representational variation, the observed response exhibits a consistent structure across controls and interventions, indicating that it forms part of the computation supporting the final decision.

\paragraph{Behavioral robustness is insufficient for mechanistic robustness.}
Option-order consistency is commonly interpreted as evidence that a model's reasoning is robust. Our results challenge this interpretation. Models that remain correct under both option orders nevertheless exhibit systematic representational differences and architecture-dependent routing. Consequently, behavioral invariance and representational invariance should be regarded as distinct properties. Studies that draw mechanistic conclusions from hidden states should therefore evaluate order interactions explicitly rather than assuming that behavioral agreement implies equivalent internal computation. More broadly, behavioral evaluation and mechanistic evaluation provide complementary perspectives: one characterizes what a model predicts, whereas the other reveals how that prediction is internally produced.

\paragraph{Evidence beyond local answer readout.}
The functional intervention strengthens this interpretation. After removing order-specific local answer-readout geometry, more than 99.5\% of the discovered stress direction remains, and removing this residual still degrades held-out correct-answer margins in both model families. This indicates that latent semantic stress cannot be explained solely by direct classifier readout directions. Instead, the representation contains a broader semantic component that contributes to the computation leading to the final decision while remaining largely orthogonal to local output decoding. The consistency of this result across independently estimated discovery and evaluation splits further supports that the effect is not simply driven by overfitting to a particular decision boundary.

\paragraph{A model-agnostic phenomenon with architecture-specific expression.}
The phenomenon replicates across independent model families, yet its expression is not identical. Qwen exhibits pronounced option-order routing, InternVL reproduces the structural and functional effects with smaller magnitude, and Gemma provides only partial structural replication. Such variation is expected because different architectures need not encode semantic competition in the same coordinates or layers. The reproducible finding is therefore not a universal direction, but a common computational phenomenon: latent semantic competition beneath behaviorally correct multimodal decisions. These differences highlight that while the implementation of semantic competition may be architecture-dependent, its existence appears considerably more general across the tested systems.

\paragraph{Relation to uncertainty and confidence.}
Our objective differs fundamentally from uncertainty estimation or error prediction. Because \sse{} conditions exclusively on strict-correct decisions, it measures how false semantic alternatives influence internal computation after behavioral failure has already been excluded. Although larger stress tends to accompany smaller correct-answer margins, the phenomenon remains observable across all margin levels and selectively influences the already-correct decision boundary. This suggests that latent semantic stress captures an aspect of internal semantic processing that is related to, but not reducible to, model confidence. Extending this signal into calibrated uncertainty prediction would require a separate study including both correct and incorrect decisions.

\section{Limitations and Responsible Use}

This study focuses on binary forced-choice evaluation, decoder hidden states, and four open-weight MLLMs; whether the same phenomenon extends to free-form generation, larger model families, or earlier multimodal fusion stages remains an open question. The lexical control is intentionally conservative, while the same-image human-positive control is currently available only for Qwen. Pairwise behavior matching also reduces the available image-control sample, particularly for the InternVL aligned--shuffled comparison. Our functional intervention demonstrates causal relevance on SugarCrepe, but future work should investigate whether analogous latent semantic stress exists in open-ended generation, retrieval-augmented reasoning, and interactive multimodal agents. Accordingly, \sse{} should be viewed as a mechanistic diagnostic for hidden semantic competition rather than a calibrated measure of deployment risk.

\section{Conclusion}

We introduce \sse{} to reveal the latent semantic stress concealed by correct multimodal decisions. Across SugarCrepe and Winoground, strict-correct Qwen3-VL decisions exhibit a distributed preserve-anchored response, and InternVL replicates the fixed-band effect. Positive-caption, decision-matched, and image controls show that this response exceeds surface variation and grows with aligned visual evidence. Image-disjoint interventions connect the geometry to held-out margins: over 99.5\% of the stress-direction norm remains after direct local-readout removal, and this residual is damaging in both option orders and model families. Correct outputs can therefore hide a visually modulated internal decision process whose structure and consequence are visible only beyond behavioral accuracy.

\bibliography{references}
\end{document}